\documentclass[11pt]{article}

\usepackage[]{acl}

\usepackage{times}
\usepackage{latexsym}

\usepackage[T1]{fontenc}

\usepackage[utf8]{inputenc}

\usepackage{microtype}

\usepackage{inconsolata}

\usepackage{graphicx}

\usepackage{amsmath,amssymb,textcomp}
\usepackage{booktabs,array}
\usepackage{microtype}
\usepackage{xurl}
\usepackage{multirow}
\usepackage{pgfplots}
\pgfplotsset{compat=1.17}
\usepackage{float}

\title{Does Code-Mixed Training Data Help? A Size-Matched Study of Hausa Sentiment Classification}

\author{
  \textbf{Amina Imam Abubakar\textsuperscript{1}},
  \textbf{Abdulhamid Abubakar\textsuperscript{2}},
  \textbf{Abubakar Auwal Khalid\textsuperscript{3}},\\
  \textbf{Lukman Jibril Aliyu\textsuperscript{4}},
  \textbf{Ismail Ismail Tijjani\textsuperscript{5}},
  \textbf{Shamsuddeen Hassan Muhammad\textsuperscript{6}}
\\
\\
  \textsuperscript{1}University of Abuja,
  \textsuperscript{2}Nasarawa State University Keffi,\\
  \textsuperscript{3}Usmanu Danfodiyo University Sokoto,
  \textsuperscript{4}Arewa Data Science Academy,\\
  \textsuperscript{5}Bayero University Kano,
  \textsuperscript{6}Imperial College London
}

\begin{document}
\maketitle
\begin{abstract}
Hausa social-media text often mixes Hausa with English, yet it is unclear whether sentiment classifiers benefit from code-mixed training data once the amount of data is held constant.
We study this question on AfriSenti-Hausa with three XLM-R-family encoders.
We first show that a common dictionary-based code-mix heuristic is invalid on this data: it labels 76\% of training tweets as code-mixed, mostly because of the \texttt{@user} placeholder and Hausa words that are spelled like English words, and it agrees with two independent token-level language-identification methods at chance level ($\kappa{=}0.06$).
With a validated labeler (about 8\% code-mixed; 0.95 precision against human annotation) and train/dev preprocessing matched to the official test set, we compare monolingual, code-mixed and combined training sets of equal size and class balance.
Composition has little overall effect at matched volume ($|\Delta|\le1.3$ F1 with our labeler, up to 1.7 with an independent one).
For XLM-R-base, the encoder without African-language adaptation, code-mixed training raises F1 on code-mixed test tweets by 10.6 points at 756 training tweets. This gain survives Holm correction, replicates with an independent GlotLID-based labeler (+8.1) and against a strictly monolingual pool (+11.0), and is not explained by class balance, tweet length, English-dominant tweets or near-duplicates of training tweets.
For the African- and Hausa-adapted encoders the gain is about 3 to 5 points and not robust. At full training size a smaller gain remains for XLM-R-base (+4.1, borderline) and none for the adapted models.
Volume dominates composition: using the full training set adds 8 to 15 F1 points.
\end{abstract}

\section{Introduction}\label{introduction}

Sentiment analysis identifies the opinions and attitudes expressed in text, particularly in user-generated content such as social media posts \citep{Nankani2020}. Multilingual datasets have extended it to many languages \citep{Alayba2018}, but low-resource languages such as Hausa still lack annotated data, linguistic resources and tools.

Hausa is one of the most widely spoken languages in West Africa, and its users frequently code-mix, alternating between languages within a single sentence or discourse \citep{Muhammad2022}.
\citet{Abubakar2021} annotated a corpus of monolingual Hausa and English--Hausa code-mixed tweets and found that combining features from both languages outperformed monolingual features alone, so code-mixing is a common pattern that affects sentiment systems.
Benchmarks such as NaijaSenti and AfriSenti \citep{Muhammad2022,Muhammad2023a} contain a significant fraction of such tweets but do not mark them, so studying them requires identifying code-mixed tweets automatically.

Whether combining monolingual and code-mixed data beats training on either alone is easy to misjudge: if the combined set is also larger, any gain may come from volume rather than from complementary data.
We therefore ask whether training data composition matters for Hausa sentiment analysis once volume is controlled, comparing monolingual, code-mixed and combined training sets of equal size.

To address this question, we use the Hausa Twitter subset of AfriSenti \citep{Muhammad2023a} and three XLM-R-family encoders with different degrees of Hausa adaptation.
Answering it requires two things that are easy to get wrong.
First, a valid way to identify code-mixed tweets: we find that a simple English-dictionary heuristic labels three quarters of Hausa tweets as code-mixed, almost entirely spuriously.
Second, a comparison that controls for volume, class balance and preprocessing, since code-mixed Hausa tweets are more often positive and longer than monolingual ones, and the official test split is preprocessed differently from train and dev.
Our contributions are:
    \begin{enumerate}
        \item We show that a dictionary-based code-mix heuristic fails on Hausa, and we build a frequency-plus-LID labeler that agrees with an independent GlotLID-based labeler ($\kappa{=}0.78$) and reaches 0.95 precision against human annotation.
        \item We document a preprocessing mismatch between the official AfriSenti-Hausa test split and its train/dev splits, and correct for it.
        \item We run a controlled comparison of training-data composition at matched volume and class balance, with three models, multiple subsamples and seeds, paired hierarchical bootstrap tests with Holm correction, learning curves, and checks for class balance, length, English-dominant tweets, train--test near-duplicates, subsample overlap, an independent labeler and a strictly monolingual comparison pool.
        \item We find little overall composition effect and a much larger effect of volume. Code-mixed data helps \emph{on code-mixed inputs} for the non-adapted encoder, strongly at small training sizes and less at full size; for adapted encoders we find no reliable benefit.
    \end{enumerate}

\section{Related Works}\label{related-works}

Most work on Hausa sentiment has focused on monolingual classification and on resources such as lexicons and annotated corpora, with little attention to the effect of code-mixed training data.
\citet{Abubakar2021} combined features from English and Hausa for tweets that are monolingual Hausa or English--Hausa code-mixed, and \citet{Abubakar2023} improved on this with a CNN--LSTM model over pretrained bilingual embeddings.
NaijaSenti \citep{Muhammad2022} provides annotated tweets and a lexicon for Hausa, Igbo, Yorùbá and Nigerian Pidgin, and finds that language-specific models and language-adaptive fine-tuning outperform general multilingual ones; AfriSenti \citep{Muhammad2023a} extends this to over 110,000 tweets in 14 African languages and is the dataset we use.

Further advances have demonstrated the effectiveness of transformer-based architectures for sentiment classification in African languages. \citet{Raychawdhary2023} fine-tuned the AfriBERTa-large model using the AfriSenti-SemEval Shared Task 12 dataset for Hausa and
Igbo tweets, showing that pretrained transformer models can deliver strong performance even when trained on relatively limited multilingual datasets. Similarly, \citet{Salahudeen2023} evaluated several pretrained language models across fourteen low-resource African
languages and reported that Hausa, Igbo, and Yorùbá consistently achieved higher classification performance than many of the other languages included in the study. In addition, \citet{Muhammad2023b} provided a comprehensive review of the methodologies adopted by the ten highest-performing systems in the AfriSenti-SemEval Shared Task, highlighting the effectiveness of transformer-based models, transfer learning, and multilingual fine-tuning for sentiment analysis.

Outside African languages, code-mixed sentiment has been studied mainly for Hindi--English and Spanish--English, e.g.\ SentiMix \citep{patwa-etal-2020-semeval} and the LinCE and GLUECoS benchmarks \citep{aguilar-etal-2020-lince,khanuja-etal-2020-gluecos}.
These resources come with token-level language tags; for African languages such tags are rare, so code-mixing must be inferred automatically.
We measure mixing with a simplified token-level variant of the Code-Mixing Index \citep[CMI;][]{das-gamback-2014-identifying,gamback-das-2016-comparing} computed over automatic token tags, and we compare word-frequency tagging with the GlotLID language identifier \citep{kargaran-etal-2023-glotlid}.
Code-switching has been surveyed from linguistic and social perspectives \citep{dogruoz-etal-2021-survey} and, for NLP, across more than 400 papers \citep{winata-etal-2023-decades}. \citet{zhang-etal-2023-multilingual} find that multilingual large language models, prompted zero- or few-shot, underperform much smaller fine-tuned models on code-switched tasks including sentiment analysis. For African languages, AfroLID \citep{adebara-etal-2022-afrolid} is a neural language identifier covering 517 African languages and varieties, and AfroBench \citep{ojo-etal-2025-afrobench} reports results for large language models on AfriSenti among its datasets; we use neither, and a comparison with AfroLID is a natural extension of our word-frequency/GlotLID comparison.

None of these studies compares monolingual, code-mixed and combined training data at a fixed training size, or validates how code-mixed tweets are identified; we do both.

\section{Methodology}\label{methodology}

\subsection{Dataset}\label{dataset}
We use the Hausa subset of AfriSenti \citep{Muhammad2023a} (Hugging Face \texttt{masakhane/afrisenti}, files \texttt{data/hau/\{train,dev,test\}.tsv}, revision \texttt{eb42667}): 22,152 tweets labelled negative, neutral or positive, in the official splits of 14,172 train, 2,677 validation and 5,303 test tweets. The three classes are nearly balanced in every split (32--35\% each; Table~\ref{tab:distribution} in Appendix~\ref{app:data}).

\paragraph{Preprocessing mismatch.}
The official test split is already normalised, while train and dev are raw (Table~\ref{tab:preproc}, Appendix~\ref{app:data}).
Test tweets are lowercased, with mentions, URLs, digits, punctuation, \texttt{\#} and emoji removed; train and dev keep all of these, and every train and dev tweet contains \texttt{@user}. Since no raw test text is publicly available, we apply the same normalisation to train and dev.
Models trained on raw tweets and tested on normalised ones would otherwise face a train--test shift that is unrelated to code-mixing: in full-data runs (3 seeds), training on raw text lowers overall test F1 by 2.0, 1.3 and 0.8 points for our three encoders (95\% CIs exclude 0).

\subsection{Identifying Code-Mixed vs. Monolingual Tweets}\label{sec:labeler}

\paragraph{A dictionary heuristic fails.}
As our first attempt, we marked a tweet as code-mixed when at least 25\% of its tokens appear in an English word list (NLTK).
On AfriSenti-Hausa this labels 75.6\% of train, 75.2\% of validation and 50.2\% of test tweets as code-mixed.
The train--test gap comes entirely from \texttt{@user}: the token \texttt{user} is in the word list and occurs in every train tweet but in no test tweet.
Removing mentions brings all splits to about 50\%, and the remaining hits are mostly Hausa words that are spelled like English words (\textit{sai, dan, mana, shi, nan, kai, sun, don}) or the name \textit{Allah}.
A frequent-English list does not fix this (\textit{dai, mai, ina, wai, har} remain).

\paragraph{Frequency-contrast labeler (v4).}
After normalisation, a token counts as English if its English Zipf frequency \citep{speer-2022-wordfreq} is at least 3.0 and exceeds its Hausa Zipf frequency by at least 1.5; Hausa frequencies come from the AfriBERTa Hausa corpus \citep{ogueji-etal-2021-small}.
We use $\mathrm{CMI}=n_{\mathrm{en}}/n$, the share of a tweet's $n$ tokens that are English, and call a tweet code-mixed if it has at least two English tokens and $\mathrm{CMI}\ge0.15$.
Unlike the original CMI, which is 0 for a single-language tweet, this score is close to 1 for an all-English tweet; Section~\ref{sec:robust} checks that such tweets do not drive our results.

\paragraph{GlotLID and ensemble.}
Independently, we tag each token with GlotLID v4 \citep{kargaran-etal-2023-glotlid}; a token is English if its top label is \texttt{eng\_Latn} with $p\ge0.5$, and the same tweet-level rule applies.
The two methods make complementary errors: GlotLID recovers English content words and loans (\textit{birthday, lockdown}) but tags names and some Hausa homographs as English, while v4 is better on short function words.
Our final labeler (\emph{ensemble}) takes v4 and adds GlotLID-English tokens that also have English Zipf $\ge3$ and an English--Hausa margin $\ge0.5$, excluding the homographs \textit{can} and \textit{saw}.

\paragraph{Agreement.}
v4 and GlotLID agree well with each other ($\kappa{=}0.78$), and the ensemble agrees with them at $\kappa{=}0.90$ and $0.85$; the dictionary heuristic agrees with both at chance level ($\kappa{=}0.06$; Table~\ref{tab:labelers} in Appendix~\ref{app:data}).
The ensemble is not independent of v4: it only adds tokens, so every v4 code-mixed tweet is also an ensemble code-mixed tweet, and 90\% of GlotLID's code-mixed tweets are too.
All valid labelers find a similar code-mix rate in every split (7--8\%), so the train--test gap disappears.

\paragraph{Human validation.}
A fluent Hausa--English speaker annotated 500 tweets (321 from train, 54 from validation, 125 from test), sampled in three strata (200 heavy, 150 light and 150 unmixed by v4's CMI) and reweighted to the population.
The labelers, their thresholds and all training labels were fixed before the annotation was collected, so the scores below are not tuned on it.
For each tweet the annotator marked whether it uses English and listed the English words (guidelines in Appendix~\ref{app:guide}).
Defining code-mixing as at least two English words, the ensemble reaches 0.95 precision (95\% CI 0.92--0.98) and 0.49 recall (0.41--0.57) at population level (F1 0.64), the best of all labelers, while the dictionary heuristic has 0.20 precision (Table~\ref{tab:gold}); CIs come from a stratified bootstrap.
Under the looser definition of any English word, precision stays at 0.97 but recall falls to 0.32.
Most missed tokens are short function words (\textit{i, of, u, is, my, to}), which the labelers skip on purpose because several are also Hausa words (\textit{to, in, a, me, so}).
Our code-mixed pool is therefore clean, but the monolingual pool is not: an estimated 15\% of all tweets contain two or more English words, against the 8\% we label, so roughly 8\% of ``monolingual'' tweets also contain English.
Our conditions thus contrast tweets with substantial English content against all other tweets; a rerun against a strictly monolingual pool gives the same results (Section~\ref{sec:robust}).

\paragraph{Confounds.}
Even with valid labels, code-mixed tweets differ from monolingual ones: about half are positive (English is used heavily for praise and congratulations; monolingual tweets are about one third positive), and they are longer (median 12 vs.\ 9 tokens on test).
Our design controls for class balance, and we check the effect of length separately (Section~\ref{sec:robust}).

\begin{table}[H]
\centering\small
\begin{tabular}{lccc}
\toprule
labeler & P & R & F1 \\
\midrule
dictionary (v1) & 0.20 & 0.88 & 0.33 \\
v4 & 0.96 & 0.42 & 0.58 \\
GlotLID (token) & 0.88 & 0.45 & 0.59 \\
ensemble & \textbf{0.95} & \textbf{0.49} & \textbf{0.64} \\
\bottomrule
\end{tabular}
\caption{Labelers against human annotation (500 stratified tweets, population-weighted). Gold: the tweet contains $\ge$2 English words.}
\label{tab:gold}
\end{table}

\begin{table}[H]
\centering\small
\setlength{\tabcolsep}{4pt}
\begin{tabular}{lrrrrr}
\toprule
 & \multicolumn{3}{c}{code-mixed (\%)} & \multicolumn{2}{c}{$\kappa$ vs} \\
labeler & train & dev & test & v4 & GlotLID \\
\midrule
dictionary (v1) & 75.6 & 75.2 & 50.2 & 0.06 & 0.06 \\
v4 & 6.6 & 6.6 & 6.6 & -- & 0.78 \\
GlotLID (token) & 7.3 & 7.0 & 7.1 & 0.78 & -- \\
ensemble & 8.0 & 8.1 & 7.7 & 0.90 & 0.85 \\
\bottomrule
\end{tabular}
\caption{Share of tweets labelled code-mixed (\%) and agreement (Cohen's $\kappa$, 22,152 tweets) with the v4 and GlotLID labelers. Ensemble counts: 1,127 train, 217 dev, 410 test.}
\label{tab:labelers}
\end{table}

\subsection{Size-Matched Training Conditions}\label{size-matched-training-conditions}

\emph{Matched} conditions hold size and class balance fixed: \textbf{monolingual}, \textbf{code-mixed} and \textbf{combined} (half each) training sets of $N{=}756$ tweets with 252 per class; 756 is the largest class-balanced set the code-mixed pool (1,127 training tweets) allows.
Each condition is drawn three times (subsamples) and trained with five seeds (13, 42, 2024, 7, 99). The code-mixed pool has only 252 negative tweets (322 neutral, 553 positive), so every code-mixed subsample contains all of them and draws 756 of 1,127 tweets; the variance across code-mixed subsamples is therefore a lower bound.
\emph{Natural} conditions use each pool at full size (monolingual 13,045; code-mixed 1,127; all 14,172) with three seeds;  the all-versus-monolingual contrast uses five.
Learning curves repeat the matched comparison at $N\in\{150,300,450,600\}$ (one subsample, three seeds).
For model selection we use a validation set balanced between code-mixed and monolingual tweets (217 each); the official test set is used unchanged.

\subsection{Models}\label{models}

We compare three encoders with the same architecture and different degrees of Hausa adaptation, so that differences can be attributed to adaptation rather than architecture.
XLM-R-base \citep{Conneau2020} is pretrained with masked language modelling (MLM) on 100 languages, including Hausa, but is not optimised for African languages.
AfroXLMR-base \citep{Alabi2022} continues MLM training of XLM-R on 17 African languages, including Hausa, and three high-resource languages widely spoken in Africa.
XLMR-base-Hausa \citep{Adelani2021} continues MLM training of XLM-R-base on Hausa CC-100 text (language-adaptive fine-tuning).

We fine-tune with AdamW, batch size 16, maximum length 128, weight decay 0.01 and 10\% linear warmup, for 10 epochs (4 when $N>3{,}000$), using fp16 on a single RTX 3090 (details in Appendix~\ref{app:training}).
We select the learning rate per model from $\{1,2,3,5\}{\times}10^{-5}$ on the combined condition (selected: $2{\times}10^{-5}$ for XLM-R-base, $5{\times}10^{-5}$ for AfroXLMR-base and $3{\times}10^{-5}$ for XLMR-base-Hausa) and keep the best epoch by macro-F1 on the balanced validation set.
No run collapsed (best validation macro-F1 $<0.30$) across all 855 fine-tuning runs.

\subsection{Baselines}\label{baselines}

We use two baselines: a majority-class classifier, and TF-IDF features (unigrams and bigrams, at most 20,000 features, min\_df${=}2$) with L2-regularised logistic regression (scikit-learn, 1,000 iterations).

\section{Experiment and Results}\label{experiment-and-results}

\subsection{Evaluation Protocol}\label{evaluation-protocol}

We report weighted F1 on the full official test set (5,303 tweets) and on its code-mixed (410) and monolingual (4,893) subsets, as identified by the ensemble labeler.
Matched conditions are averaged over 3 subsamples $\times$ 5 seeds and natural conditions over 3 seeds (5 for the all-versus-monolingual contrast); we report mean $\pm$ standard deviation.
Both baselines are deterministic, so their matched scores average the three subsamples (sd $\le$1.6) and their natural scores are single runs.
Differences between conditions are tested with a paired hierarchical bootstrap that resamples both (subsample, seed) run pairs and test tweets ($B{=}1000$), and we apply Holm correction \citep{holm-1979-simple} over the 27 tests at $N{=}756$ (3 models $\times$ 3 contrasts $\times$ 3 test subsets).
Code, per-tweet code-mix labels (without tweet text) and all run predictions are released with the paper (link withheld for anonymous review).

\subsection{Baseline Results}\label{baseline-results}

The majority-class baseline scores 16.5--17.0 weighted F1 in every condition.
For TF-IDF with logistic regression (Table~\ref{tab:main}), monolingual training is best overall at matched size (61.9 vs.\ 60.2 code-mixed and 60.8 combined), code-mixed training is best on code-mixed test tweets (66.0 vs.\ 57.7, a gain of 8.3), and the full training set is best of all (74.5).
Since a bag of words has no cross-lingual representation, its code-mixed gain must come from vocabulary shared between code-mixed training and test tweets (Section~\ref{sec:robust}).

\begin{table*}[t]
\centering\small
\begin{tabular}{ll r ccc}
\toprule
model & training condition & $N$ & all & code-mixed test & monolingual test \\
\midrule
\multirow{5}{*}{TF-IDF + LR}
 & monolingual & 756 & 61.9 & 57.7 & 62.2 \\
 & code-mixed & 756 & 60.2 & 66.0 & 59.7 \\
 & combined & 756 & 60.8 & 63.1 & 60.6 \\
 & monolingual (natural) & 13,045 & 73.6 & 68.7 & 74.0 \\
 & all (natural) & 14,172 & 74.5 & 74.9 & 74.5 \\
\midrule
\multirow{5}{*}{XLM-R-base}
 & monolingual & 756 & 59.9\,{\scriptsize$\pm$1.0} & 59.4\,{\scriptsize$\pm$2.6} & 59.9\,{\scriptsize$\pm$1.0} \\
 & code-mixed & 756 & 60.4\,{\scriptsize$\pm$1.6} & \textbf{70.0}\,{\scriptsize$\pm$1.8} & 59.5\,{\scriptsize$\pm$1.7} \\
 & combined & 756 & 60.5\,{\scriptsize$\pm$1.3} & 64.9\,{\scriptsize$\pm$2.6} & 60.2\,{\scriptsize$\pm$1.3} \\
 & monolingual (natural) & 13,045 & 74.3\,{\scriptsize$\pm$0.7} & 73.7\,{\scriptsize$\pm$3.2} & 74.3\,{\scriptsize$\pm$0.5} \\
 & all (natural) & 14,172 & \textbf{74.7}\,{\scriptsize$\pm$0.3} & 77.8\,{\scriptsize$\pm$2.4} & 74.4\,{\scriptsize$\pm$0.3} \\
\midrule
\multirow{5}{*}{AfroXLMR-base}
 & monolingual & 756 & 68.3\,{\scriptsize$\pm$1.3} & 70.1\,{\scriptsize$\pm$1.6} & 68.1\,{\scriptsize$\pm$1.3} \\
 & code-mixed & 756 & 67.8\,{\scriptsize$\pm$1.2} & \textbf{73.3}\,{\scriptsize$\pm$1.8} & 67.4\,{\scriptsize$\pm$1.2} \\
 & combined & 756 & 69.1\,{\scriptsize$\pm$1.2} & 71.2\,{\scriptsize$\pm$1.8} & 68.9\,{\scriptsize$\pm$1.1} \\
 & monolingual (natural) & 13,045 & 78.0\,{\scriptsize$\pm$1.9} & 79.8\,{\scriptsize$\pm$3.0} & 77.9\,{\scriptsize$\pm$1.8} \\
 & all (natural) & 14,172 & \textbf{79.2}\,{\scriptsize$\pm$0.5} & 81.2\,{\scriptsize$\pm$0.3} & 79.0\,{\scriptsize$\pm$0.5} \\
\midrule
\multirow{5}{*}{XLMR-base-Hausa}
 & monolingual & 756 & 72.2\,{\scriptsize$\pm$0.8} & 72.6\,{\scriptsize$\pm$1.5} & 72.2\,{\scriptsize$\pm$0.8} \\
 & code-mixed & 756 & 71.3\,{\scriptsize$\pm$0.8} & \textbf{75.6}\,{\scriptsize$\pm$1.6} & 70.9\,{\scriptsize$\pm$0.8} \\
 & combined & 756 & 72.5\,{\scriptsize$\pm$0.8} & 74.8\,{\scriptsize$\pm$1.5} & 72.3\,{\scriptsize$\pm$0.8} \\
 & monolingual (natural) & 13,045 & 80.6\,{\scriptsize$\pm$0.5} & 80.7\,{\scriptsize$\pm$0.8} & 80.6\,{\scriptsize$\pm$0.5} \\
 & all (natural) & 14,172 & \textbf{80.9}\,{\scriptsize$\pm$0.3} & 80.6\,{\scriptsize$\pm$1.1} & 81.0\,{\scriptsize$\pm$0.4} \\
\bottomrule
\end{tabular}
\caption{Weighted F1 (\%) on the official test set and its code-mixed and monolingual subsets (ensemble labels). Matched conditions ($N{=}756$, class-balanced) are averaged over 3 subsamples $\times$ 5 seeds and natural conditions over 3 seeds (mean $\pm$ sd). Code-mixed natural (1,127 tweets) is in Appendix~\ref{app:natural}. Majority baseline: 16.5--17.0. Bold: best matched condition on the code-mixed test, and best condition overall.}
\label{tab:main}
\end{table*}

\subsection{Little overall composition effect at matched volume}
At $N{=}756$, the three training conditions are within 1.3 F1 of each other on the full test set for every model (Table~\ref{tab:main}).
No overall contrast between code-mixed and monolingual training is significant after Holm correction.
The combined set is nominally best for all three models (+0.3 to +0.8 over monolingual), but these gains are not significant.
Under the independent GlotLID labeler, however, code-mixed training raises XLM-R-base's overall F1 by +1.7 (significant after Holm; Section~\ref{sec:robust}), so the absence of an overall effect is firm only for the adapted models.

\subsection{Code-mixed data helps the non-adapted model on code-mixed inputs}
On the 410 code-mixed test tweets, code-mixed training beats monolingual training for every model (Table~\ref{tab:gains}): by +10.6 F1 for XLM-R-base (95\% CI [7.0, 13.9], significant after Holm), and by +3.2 and +2.9 for AfroXLMR-base and XLMR-base-Hausa (uncorrected $p{=}0.01$ and $0.03$; not significant after Holm, and not robust to the checks in Section~\ref{sec:robust}).
The gain on code-mixed inputs comes at little cost on monolingual tweets ($-0.4$ to $-1.3$).
The TF-IDF baseline shows a similar gain (+8.3), which points partly to lexical overlap (Section~\ref{sec:robust}).
The gain is largest for the model without African-language adaptation, which suggests that adaptation already provides much of what code-mixed training data teaches.

\subsection{At full size the effect shrinks}
Adding the 1,127 code-mixed tweets to the 13,045 monolingual ones (5 seeds each) raises F1 on code-mixed test tweets by +4.1 [0.2, 8.3] for XLM-R-base (uncorrected $p{=}0.04$) and by +0.7 and +0.6 for the adapted models (CIs include 0); overall F1 changes by at most 0.8.
Scoring the final epoch instead of the dev-selected one gives the same picture (+4.6, 0.0, +0.5), so checkpoint selection does not drive these numbers.

\subsection{Learning curves}
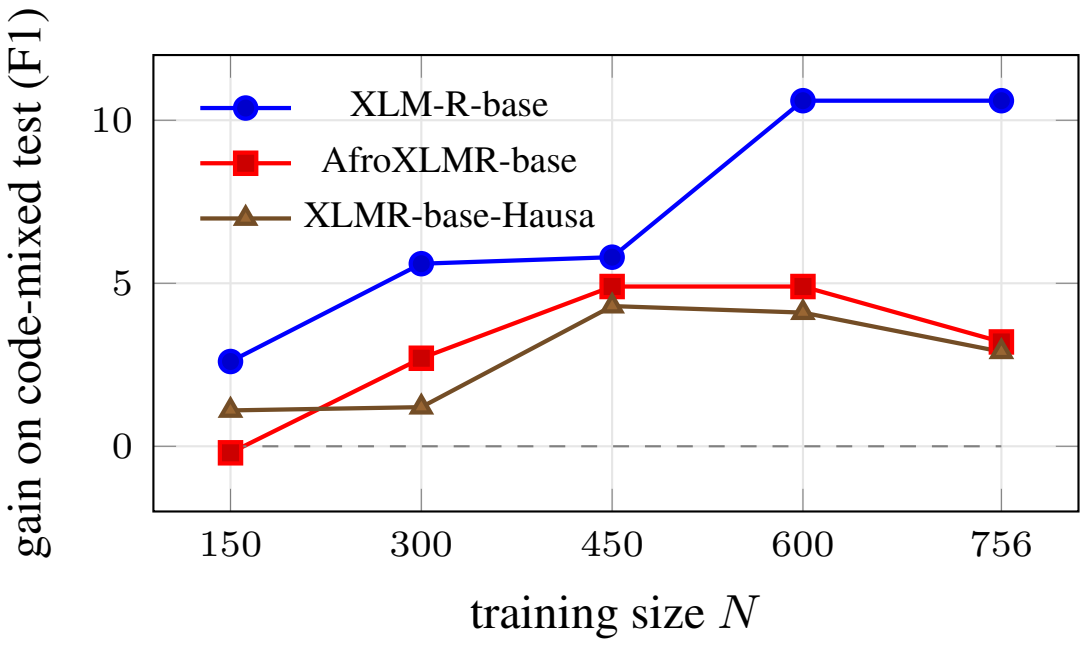
\begin{figure}[t]
\centering
\begin{tikzpicture}
\begin{axis}[width=\columnwidth, height=4.6cm, xlabel={training size $N$}, ylabel={gain on code-mixed test (F1)},
  xtick={150,300,450,600,756}, ymin=-2, ymax=12, legend pos=north west, legend style={font=\scriptsize, draw=none, fill=none},
  tick label style={font=\scriptsize}, label style={font=\small}, grid=major, grid style={gray!20}]
\addplot+[mark=*, thick] coordinates {(150,2.6) (300,5.6) (450,5.8) (600,10.6) (756,10.6)};
\addplot+[mark=square*, thick] coordinates {(150,-0.2) (300,2.7) (450,4.9) (600,4.9) (756,3.2)};
\addplot+[mark=triangle*, thick] coordinates {(150,1.1) (300,1.2) (450,4.3) (600,4.1) (756,2.9)};
\addplot[gray, dashed, forget plot] coordinates {(150,0) (756,0)};
\legend{XLM-R-base, AfroXLMR-base, XLMR-base-Hausa}
\end{axis}
\end{tikzpicture}
\caption{Gain of code-mixed over monolingual training on the code-mixed test subset, by training size (3 runs per point for $N\le600$; 15 at $N{=}756$).}
\label{fig:curves}
\end{figure}

Figure~\ref{fig:curves} shows the gain on code-mixed test tweets as training size grows.
For XLM-R-base it grows with $N$, from $+2.6$ at $N{=}150$ to $+10.6$ at $N\ge600$; for the adapted models it peaks at about $+4$ to $+5$ around $N{=}450$--600 and is smaller at $N{=}756$ ($+3.2$ and $+2.9$).
At the smallest size ($N{=}150$), code-mixed-only training \emph{hurts} the overall performance of the adapted models ($-4.6$ and $-7.7$ F1 vs.\ monolingual), presumably because 150 code-mixed tweets cover too little of the monolingual majority of the test set; this gap closes by $N{=}300$.
Overall F1 under monolingual and combined training is still rising at $N{=}756$ for every model, while code-mixed-only training flattens after $N{=}600$ (Table~\ref{tab:curves}; the plotted gains are in Table~\ref{tab:curvegains}).

\subsection{Volume dominates composition}
Moving from 756 matched tweets to the full training set adds 8 to 15 F1 for every model (Table~\ref{tab:main}), an order of magnitude more than any composition effect overall.
The full combined set is the best or tied-best condition for every model, including on code-mixed test tweets, where it reaches 77.8--81.2.
In almost every condition XLMR-base-Hausa scores highest, followed by AfroXLMR-base and then XLM-R-base, confirming the value of language-specific adaptation.

\begin{table}[t]
\centering\small
\setlength{\tabcolsep}{3.5pt}
\begin{tabular}{lrrr}
\toprule
 & XLM-R & AfroX. & XLMR-Ha \\
\midrule
overall & +0.5 & $-$0.5 & $-$0.9$^*$ \\
code-mixed test & \textbf{+10.6}$^\dagger$ & +3.2$^*$ & +2.9$^*$ \\
\quad class-reweighted & +9.8$^*$ & +3.5$^*$ & +3.6 \\
\quad Hausa--English (383) & +10.1$^*$ & +2.4 & +2.5 \\
\quad no near-dupl.\ (362) & +10.1$^*$ & +1.8 & +2.2 \\
\quad strict mono pool & +11.0$^*$ & +4.6$^*$ & +3.7$^*$ \\
\quad $N{=}378$ & +6.7$^*$ & +3.6$^*$ & +3.2$^*$ \\
\quad heavy (CMI$>$.33) & +14.8$^*$ & +4.7$^*$ & +4.5$^*$ \\
\quad light & +7.7$^*$ & +2.0 & +1.7 \\
monolingual test & $-$0.4 & $-$0.8 & $-$1.3$^*$ \\
\quad length-matched & +0.3 & $-$0.2 & $-$0.6 \\
\midrule
v4: code-mixed & \textbf{+9.7}$^\dagger$ & +4.6$^*$ & +2.9 \\
GlotLID: overall & +1.7$^\dagger$ & +0.6 & $-$0.4 \\
GlotLID: code-mixed & \textbf{+8.1}$^\dagger$ & +4.6$^*$ & +3.3$^*$ \\
full data: code-mixed & +4.1$^*$ & +0.7 & +0.6 \\
\bottomrule
\end{tabular}
\caption{Code-mixed minus monolingual training, weighted-F1 points. Top: ensemble labels, $N{=}756$. Bottom: v4 labels ($N{=}618$), GlotLID labels ($N{=}708$), and adding the code-mixed tweets at full size (all $-$ monolingual, 5 seeds). ``Strict mono pool'': monolingual tweets with no English token under any labeler. $^*$: 95\% CI excludes 0; $^\dagger$: significant after Holm correction (27 tests per labeler).}
\label{tab:gains}
\end{table}

\section{Robustness}
\label{sec:robust}
\paragraph{Class balance.}
Code-mixed test tweets are 48\% positive, against 32\% for monolingual ones.
Reweighting the code-mixed test subset to the monolingual class distribution leaves the gain essentially unchanged (+9.8, +3.5, +3.6; Table~\ref{tab:gains}).

\paragraph{Length.}
Code-mixed tweets are longer.
If the gain came from length, code-mixed-trained models should also do better on long monolingual tweets.
Reweighting the monolingual test subset to the length profile of code-mixed tweets shows no gain ($-0.6$ to $+0.3$).

\paragraph{English-dominant and Pidgin tweets.}
Because our CMI is the English token share, an all-English tweet counts as heavily mixed.
Counting a tweet as English-dominant when at most one of its tokens is a frequent Hausa word, 18 to 34 of the 410 code-mixed test tweets are English-dominant (the range depends on whether Islamic expressions and common names count as Hausa) and 9 are Nigerian Pidgin (GlotLID); the remaining 90--93\% mix Hausa and English.
On the 383 tweets left after removing the 18 clearly English-dominant and the 9 Pidgin tweets, the gain is +10.1 [6.2, 13.8] for XLM-R-base and +2.4 and +2.5 (CIs include 0) for the adapted models.

\paragraph{Near-duplicates and lexical overlap.}
The official splits share tweets: 8\% of code-mixed test tweets have an exact copy (same set of tokens) in the code-mixed training pool, and 5.4\% of monolingual test tweets have one in train.
Because each code-mixed subsample draws 67\% of its pool, code-mixed training sees more of these copies.
Removing the 48 code-mixed test tweets with token Jaccard similarity $>0.8$ to a code-mixed training tweet leaves the XLM-R-base gain at +10.1 [6.0, 14.1], while the adapted models' gains fall to +1.8 and +2.2 (CIs include 0).
More generally, code-mixed training sets cover 81\% of the tokens in code-mixed test tweets, against 60\% for monolingual ones; this explains the TF-IDF gain, and part of the encoder gains may be lexical too.

\paragraph{English in the monolingual pool.}
About 8\% of our monolingual pool contains English (\S\ref{sec:labeler}).
We therefore rerun the monolingual and combined matched conditions with a strict pool of 10,526 training tweets in which no labeler finds an English token or English function word.
Code-mixed training beats strict-monolingual training on code-mixed test tweets by +11.0 [7.3, 14.6], +4.6 [2.0, 7.6] and +3.7 [1.1, 6.8], and strict and original monolingual training differ by at most 1.4 points there (none significant).
The contamination thus does not explain the gains and at most slightly attenuates them.

\paragraph{Subsample overlap.}
Every code-mixed subsample at $N{=}756$ contains the same 252 negative tweets.
At $N{=}378$ (126 per class), where subsamples overlap less, the gains remain (+6.7 [3.4, 9.8], +3.6 and +3.2, CIs excluding 0) and vary somewhat more across subsamples (sd 1.5--2.2 vs 0.8--1.6 points), so the $N{=}756$ intervals may understate between-subsample variance modestly, but not enough to change the XLM-R-base result.

\paragraph{Dose--response.}
Splitting the code-mixed test subset at its median CMI, the gain is larger on heavily mixed tweets than on lightly mixed ones for all three models (Table~\ref{tab:gains}), but the difference between the halves is not significant for any model (XLM-R-base: +7.0 [$-$0.7, 14.7]; +6.0 [$-$0.9, 13.7] on Hausa--English tweets only), so we read it as a pattern, not as evidence.

\paragraph{Labeler sensitivity.}
Rerunning the full main stage with v4 labels instead of the ensemble ($N{=}618$; 352 code-mixed test tweets) gives the same pattern: no overall effect, gains of +9.7 (significant after Holm), +4.6 and +2.9 on code-mixed test, in the same order across models (Appendix~\ref{app:v4}).
Since every v4 code-mixed tweet is also an ensemble code-mixed tweet (86\% of the ensemble's code-mixed test tweets), this shows robustness to a stricter threshold, not replication under an independent labeler.
For an independent check we rerun the matched stage with the GlotLID token labeler alone, for labels, balanced dev set and test subsets ($N{=}708$, limited by its 237 negative training tweets; 377 code-mixed test tweets).
XLM-R-base gains +8.1 [4.6, 11.6] on code-mixed test (significant after Holm; +8.4 on the ensemble's 410 tweets) and the adapted models +4.6 and +3.3 (not significant after Holm).
Under this labeler XLM-R-base also gains +1.7 [0.7, 2.7] overall (significant after Holm), mostly through a nominal +1.2 on monolingual test, while the adapted models show no overall effect.
The small monolingual-test advantages of monolingual training for XLMR-base-Hausa seen with ensemble labels do not replicate under v4, so we do not interpret them.

\paragraph{What changes in prediction.}
Trained on monolingual tweets, XLM-R-base predicts \emph{neutral} for 32\% of code-mixed test tweets, against 25\% when trained on code-mixed tweets (gold: 26\%), and code-mixed training raises its recall on code-mixed tweets from 66\% to 81\% for positive and from 47\% to 63\% for negative ones.
Code-mixed training thus mostly teaches a non-adapted encoder that English sentiment words inside Hausa tweets carry the tweet's sentiment; the adapted models show no such shift (Appendix~\ref{app:errors}).

\section{Discussion}

For practitioners building Hausa sentiment data, the results suggest three things:
\begin{itemize}
    \item Collecting more data matters far more than its mix: at matched size the composition of training data changes overall performance by at most 1.7 F1.
    \item With a small budget and an encoder without African-language adaptation, including code-mixed examples helps on code-mixed inputs, at little cost elsewhere; a half-and-half mixture captures part of the gain while keeping overall performance at least as high as monolingual data.
    \item With an African- or Hausa-adapted encoder we find no reliable benefit of code-mixed data, and with the full training set even the non-adapted encoder gains much less (+4.1), so choosing the encoder matters more than curating the mix.
\end{itemize}

\section{Conclusion}\label{conclusion}
Controlling for volume, class balance and preprocessing, code-mixed training data changes overall Hausa sentiment performance little.
It clearly improves performance on code-mixed tweets for XLM-R-base, the model without African-language adaptation, at small training sizes, a gain that survives every check we ran, including an independent labeler and a strictly monolingual comparison pool; at full size a smaller gain remains.
For adapted models we find no reliable effect.
Volume dominates composition: the full training set adds 8--15 F1 points, far more than any change of mix.
For practitioners, collecting more data matters more than its mix; with a small budget and a non-adapted encoder, including code-mixed examples helps on code-mixed inputs at little cost elsewhere; and choosing an African- or Hausa-adapted encoder matters more than curating the mix.
Methodologically, code-mix labels from simple dictionary lookups should not be trusted for Hausa without validation; the \texttt{@user} placeholder and Hausa--English homographs alone produce a 76\% code-mix rate.
Future work should extend the study to other AfriSenti languages and to higher-recall code-mix identification, and test whether code-mix-aware training objectives can close the gap for non-adapted models.

\section*{Limitations}
   This study has several limitations. First, our automatic code-mix labels favour precision (0.95--0.97 against human annotation) over recall (0.49 for tweets with $\geq$2 English words), so our code-mixed condition covers only tweets with substantial English; about 8\% of the ``monolingual'' pool also contains English, but a rerun against a strictly monolingual pool changes the gains by at most 1.4 points. Second, the human validation uses a single annotator, so we cannot report inter-annotator agreement, and the bootstrap CIs reflect sampling error only; the annotator agreed with the dataset's sentiment labels on only 73\% of the 500 tweets ($\kappa{=}0.59$), which suggests noticeable label noise in the benchmark. Third, the code-mixed pool is small (1,127 training and 410 test tweets): this caps the matched size at 756, makes code-mixed test estimates noisier, and makes the matched code-mixed subsamples overlap (all contain the same 252 negative tweets), although a rerun at $N{=}378$ suggests the resulting understatement of variance is modest. Fourth, statistical power is limited: after Holm correction only the XLM-R-base gain on code-mixed tweets is significant, the adapted models' gains lose even nominal significance once near-duplicates or English-dominant tweets are removed, the full-size XLM-R-base gain (+4.1) is only borderline, and the overall effect for XLM-R-base depends on the labeler (+0.5 with ours, +1.7 with GlotLID). Fifth, the official splits share some tweets (8\% of code-mixed and 5.4\% of monolingual test tweets have an exact copy in train), so part of any code-mixed gain may be lexical. Sixth, the study covers Hausa--English tweets from AfriSenti only, so the findings may not generalise to other African languages, mixing patterns (e.g., with Arabic) or domains. Seventh, because the test split is distributed pre-normalised, all models see lowercased text without emoji, mentions or punctuation; training on raw text under this mismatch costs 0.8--2.0 F1, so we normalise, but we cannot measure what the normalisation of the test set itself removes. Finally, we study base-size XLM-R-family encoders only and do not evaluate large language models.
\section*{Ethics Statement}
We use a public research dataset (AfriSenti-Hausa) under its terms of use.
Our release contains no tweet text, only tweet indices, hashes and derived labels; the paper quotes three short excerpts of public test tweets, without user names, for illustration. The 500-tweet validation was annotated by a volunteer from the Hausa NLP research community who is a fluent Hausa and English speaker. The annotator was told the purpose of the annotation, took part voluntarily and without payment, and agreed to the use of the labels for research. No personal information about the annotator or the tweet authors was collected.
AI assistants were used to help write code and to edit the text; all results and text were checked by the authors.

\clearpage
\bibliography{references}

\appendix

\section{Data and Labeler Details}
\label{app:data}
Table~\ref{tab:distribution} gives the class distribution of the official splits, Table~\ref{tab:preproc} the preprocessing mismatch, and Table~\ref{tab:labelers} the code-mix rate of each labeler and their agreement.

\begin{table}[H]
\centering\footnotesize
\setlength{\tabcolsep}{3pt}
\begin{tabular}{lrrrr}
\toprule
split & tweets & negative & neutral & positive \\
\midrule
train & 14,172 & 4,573 (32.3) & 4,912 (34.7) & 4,687 (33.1) \\
dev & 2,677 & 894 (33.4) & 896 (33.5) & 887 (33.1) \\
test & 5,303 & 1,759 (33.2) & 1,789 (33.7) & 1,755 (33.1) \\
\bottomrule
\end{tabular}
\caption{Tweets and sentiment classes in the official AfriSenti-Hausa splits (class share in \% in brackets).}
\label{tab:distribution}
\end{table}

\begin{table}[H]
\centering\small
\begin{tabular}{lrrrrr}
\toprule
split & upper & emoji & punct. & URL & \texttt{@} \\
\midrule
train & 95.5 & 98.5 & 41.2 & 3.1 & 100 \\
dev   & 95.4 & 98.8 & 41.9 & 2.6 & 100 \\
test  & 0 & 0 & 0 & 0 & 0 \\
\bottomrule
\end{tabular}
\caption{Percentage of tweets containing each feature in the official AfriSenti-Hausa splits. The test split is pre-normalised.}
\label{tab:preproc}
\end{table}

\section{Error Analysis}
\label{app:errors}
Under v4 labels, XLM-R-base predicts \emph{neutral} for 27\% of code-mixed test tweets when trained on monolingual tweets and 20\% when trained on code-mixed ones (32\% vs 25\% with ensemble labels).
We call a code-mixed test tweet \emph{fixed} when at least two thirds of the code-mixed-trained runs classify it correctly and at most one third of the monolingual-trained runs do (\emph{broken}: the reverse).
For XLM-R-base, code-mixed training fixes 43 tweets and breaks 14.
Of the 39 fixed positive or negative tweets, 26 were labelled neutral by most monolingual-trained runs.
In about three quarters of them, by our own inspection (an illustration only: we knew which condition fixed each tweet), the English segment carries the sentiment, for example \textit{``wawoo nice dress \ldots\ keep it up''} (positive), \textit{``\ldots\ films din are bad''} (negative) and \textit{``\ldots\ this is so pathetic''} (negative).
For the adapted models, fixed and broken tweets roughly balance (15 vs 11 for AfroXLMR-base, 11 vs 14 for XLMR-base-Hausa), and fixed tweets are not more English-heavy than other code-mixed tweets, so their gains are spread thinly across many tweets rather than concentrated in a clear error type.

\section{Code-Mixed Natural Condition}
\label{app:natural}

\begin{table}[H]
\centering\small
\setlength{\tabcolsep}{4pt}
\begin{tabular}{lccc}
\toprule
model & all & code-mixed & mono \\
\midrule
TF-IDF + LR & 54.2 & 64.2 & 53.3 \\
XLM-R-base & 58.8\,{\scriptsize$\pm$2.0} & 69.3\,{\scriptsize$\pm$1.2} & 57.8\,{\scriptsize$\pm$2.3} \\
AfroXLMR-base & 68.3\,{\scriptsize$\pm$1.1} & 75.1\,{\scriptsize$\pm$1.7} & 67.7\,{\scriptsize$\pm$1.1} \\
XLMR-base-Hausa & 71.9\,{\scriptsize$\pm$0.5} & 75.7\,{\scriptsize$\pm$0.3} & 71.5\,{\scriptsize$\pm$0.5} \\
\bottomrule
\end{tabular}
\caption{Training on all 1,127 code-mixed tweets (natural size, unbalanced classes; 3 seeds). Weighted F1 (\%) on the full test set and its subsets. Despite 49\% more data than the matched condition ($N{=}756$), overall F1 for the three encoders changes by only $-1.6$ to $+0.6$. TF-IDF + LR drops by 6.0 (60.2 to 54.2) } 
\label{tab:cmnatural}
\end{table}

\section{Learning Curves}
\label{app:curves}
Table~\ref{tab:curvegains} gives the gains plotted in Figure~\ref{fig:curves}, and Table~\ref{tab:curves} the overall F1 behind them.

\begin{table}[H]
\centering\small
\setlength{\tabcolsep}{3pt}
\begin{tabular}{lccccc}
\toprule
model & 150 & 300 & 450 & 600 & 756 \\
\midrule
XLM-R-base & +2.6 & +5.6 & +5.8 & +10.6 & +10.6 \\
AfroXLMR-base & $-$0.2 & +2.7 & +4.9 & +4.9 & +3.2 \\
XLMR-base-Hausa & +1.1 & +1.2 & +4.3 & +4.1 & +2.9 \\
\bottomrule
\end{tabular}
\caption{Code-mixed minus monolingual training on the code-mixed test subset (weighted-F1 points) by training size $N$.}
\label{tab:curvegains}
\end{table}

\begin{table}[H]
\centering\small
\setlength{\tabcolsep}{3.5pt}
\begin{tabular}{llccccc}
\toprule
model & condition & 150 & 300 & 450 & 600 & 756 \\
\midrule
\multirow{3}{*}{XLM-R} & mono & 56.5 & 58.0 & 58.7 & 59.5 & 59.9 \\
 & code-mixed & 55.9 & 58.2 & 60.1 & 60.6 & 60.4 \\
 & combined & 54.7 & 57.9 & 57.0 & 59.5 & 60.5 \\
\midrule
\multirow{3}{*}{AfroXLMR} & mono & 61.4 & 64.1 & 65.5 & 67.2 & 68.3 \\
 & code-mixed & 56.7 & 64.1 & 65.7 & 68.2 & 67.8 \\
 & combined & 59.8 & 64.9 & 65.0 & 66.4 & 69.1 \\
\midrule
\multirow{3}{*}{XLMR-Ha} & mono & 66.6 & 69.1 & 69.9 & 72.0 & 72.2 \\
 & code-mixed & 58.9 & 68.5 & 69.6 & 71.4 & 71.3 \\
 & combined & 63.6 & 70.1 & 69.0 & 70.6 & 72.5 \\
\bottomrule
\end{tabular}
\caption{Overall weighted F1 (\%) by training size. $N\le600$: 1 subsample $\times$ 3 seeds; $N{=}756$: 3 subsamples $\times$ 5 seeds (Table~\ref{tab:main}).}
\label{tab:curves}
\end{table}

\section{Results with v4 Labels}
\label{app:v4}
Table~\ref{tab:v4} repeats the main stage with the v4 labeler in place of the ensemble (Section~\ref{sec:robust}). Fewer tweets are labelled code-mixed (940 in train), so the matched size drops to $N{=}618$.
\begin{table}[H]
\centering\small
\setlength{\tabcolsep}{4pt}
\begin{tabular}{llrccc}
\toprule
model & condition & $N$ & all & cm & mono \\
\midrule
\multirow{6}{*}{XLM-R} & mono & 618 & 59.3 & 59.7 & 59.3 \\
 & code-mixed & 618 & 60.3 & 69.3 & 59.5 \\
 & combined & 618 & 59.8 & 65.1 & 59.4 \\
 & mono (nat.) & 13,232 & 73.6 & 75.7 & 73.4 \\
 & cm (nat.) & 940 & 59.1 & 68.4 & 58.3 \\
 & all (nat.) & 14,172 & 73.9 & 78.0 & 73.6 \\
\midrule
\multirow{6}{*}{AfroXLMR} & mono & 618 & 66.5 & 69.1 & 66.4 \\
 & code-mixed & 618 & 67.2 & 73.7 & 66.8 \\
 & combined & 618 & 66.9 & 72.7 & 66.5 \\
 & mono (nat.) & 13,232 & 78.9 & 81.1 & 78.8 \\
 & cm (nat.) & 940 & 68.0 & 76.0 & 67.5 \\
 & all (nat.) & 14,172 & 78.5 & 81.1 & 78.3 \\
\midrule
\multirow{6}{*}{XLMR-Ha} & mono & 618 & 71.5 & 73.3 & 71.3 \\
 & code-mixed & 618 & 71.6 & 76.2 & 71.3 \\
 & combined & 618 & 72.0 & 74.8 & 71.9 \\
 & mono (nat.) & 13,232 & 81.0 & 81.8 & 80.9 \\
 & cm (nat.) & 940 & 71.7 & 77.0 & 71.4 \\
 & all (nat.) & 14,172 & 80.3 & 80.5 & 80.3 \\
\bottomrule
\end{tabular}
\caption{Main stage rerun with v4 code-mix labels (352 code-mixed test tweets). Weighted F1 (\%); matched rows average 15 runs, natural rows 3. The ``all (nat.)'' runs use the same data and seeds as in Table~\ref{tab:main} and differ only in the balanced dev set used to choose the epoch, which depends on the labeler: 5 of the 9 runs choose the same epoch and give identical scores, the other 4 differ by 1.0--3.4 points.}
\label{tab:v4}
\end{table}

\section{Annotation Guidelines}
\label{app:guide}
The annotator received the 500 tweets in random order, without the dataset labels or any automatic labels, and filled in four fields per tweet: whether the tweet uses English (\textit{yes/no/unsure}), the English words it contains, their own sentiment judgement (\textit{pos/neu/neg}), and optional notes.
An English word or phrase used as English counted as code-mixing, including abbreviations such as \textit{pls} and \textit{u}, English-only tweets and Nigerian Pidgin.
Islamic expressions common in Hausa (\textit{allah, wallahi, alhamdulillah}), names of people, places and organisations, loanwords written in Hausa spelling (\textit{mota, fim}), and Hausa words spelled like English words (\textit{can, sun, dan}) did not count.
The sample (321 train, 54 dev and 125 test tweets) was stratified by the v4 labeler's CMI bins (200 heavy, 150 light, 150 none) and reweighted to the population when computing precision and recall; 95\% CIs come from 1,000 bootstrap resamples within strata.

\section{Training Details}
\label{app:training}
A matched run takes about 0.6 minutes. The full study (855 fine-tuning runs) took about 12 GPU-hours.
The final-epoch scores of the full-size comparison come from predicting the test set with the last-epoch weights before the dev-selected checkpoint is reloaded.

\end{document}